\documentclass[runningheads]{llncs}

\usepackage[T1]{fontenc}
\usepackage{amsmath,amssymb}
\usepackage{bm}
\usepackage{graphicx}
\usepackage{booktabs}
\usepackage{marvosym}
\usepackage{booktabs}
\usepackage{adjustbox}

\begin{document}
\title{From Mixed Readings to Reliable NO$_{2}$ Estimates: Mechanism-Informed Historical Contribution Modeling for Mobile Sensor Calibration}

\titlerunning{Mechanism-Informed Mobile NO$_{2}$ Sensor Calibration}

\author{Yuzhuang Pian\inst{1,3,4}\orcidID{0000-0001-6201-7762} \and
Taiyu Wang\inst{2}\orcidID{0009-0001-0717-1158} \and
Qihang Li\inst{1,3,4}\orcidID{0000-0003-2665-3344} \and
Ruhui Cao\inst{1,3,4}\orcidID{0009-0009-4128-3522} \and
Yonghong Liu\inst{1,3,4}\orcidID{0009-0006-6665-106X}
\textsuperscript{\Letter}}

\authorrunning{Y. Pian et al.}

\institute{School of Intelligent Systems Engineering, Sun Yat-sen University, Shenzhen 518107, Guangdong, China \\
\email{ \{pianyzh,liqh68,caorh3\}@mail2.sysu.edu.cn}\\ \email{liuyh3@mail.sysu.edu.cn}
\and
China United Network Communications Corporation Limited, Guangzhou 510627, Guangdong, China \\
\email{wangty98@chinaunicom.cn}
\and
Guangdong Provincial Key Laboratory of Intelligent Transportation System, Guangzhou 510006, Guangdong, China \and
Guangdong Provincial Engineering Research Center for Traffic Environmental Monitoring and Control, Guangzhou 510006, Guangdong, China}

\maketitle             

\begin{abstract}
Reliable calibration of low cost sensors mounted on vehicles is essential for road level air quality monitoring. Sensor response lag and vehicle motion can cause current readings to retain information from recent exposures, while reliable reference labels remain limited. Existing calibration methods mainly rely on static mappings or implicit temporal representations, providing limited means to model historical influence explicitly or exploit unlabeled trajectories without treating mixed concentration readings as reference targets. We therefore propose the Mobility Aware Residual Inversion Network (MobiRIN), a mechanism informed framework for mobile NO$_2$ sensor calibration. MobiRIN derives a context conditioned apparent response from electrode signals and uses Mobility Adaptive Mamba2 to model sensor dynamics under irregular sampling and vehicle motion, enabling estimation of the overall historical influence and relative contributions of recent observations for finite memory calibration. Masked electrode pretraining further learns sensor dynamics and mobility patterns from unlabeled trajectories before supervised calibration, while bounded refinement and heteroscedastic uncertainty estimation improve calibration flexibility and characterize sample dependent reliability. Experiments using Guangzhou vehicle trajectories for pretraining and collocation measurements for evaluation show that MobiRIN achieves an MAE of 7.86 ppb, an RMSE of 9.97 ppb, and an sMAPE of 0.22, improving these metrics by 5.76\%, 4.50\%, and 4.35\%, respectively, over the strongest baseline. Sensitivity and ablation studies further support the selected settings and the complementary contributions of the proposed components. These results demonstrate the effectiveness of mechanism informed historical contribution modeling for mobile sensor calibration under limited reference supervision.

\end{abstract}

\section{Introduction}
High resolution air quality observations are essential for characterising urban pollution exposure and local concentration variability, particularly for traffic-related NO$_2$, which can vary substantially across streets and over short time periods\cite{liu2024mobiair}. Dense networks of low-cost sensors can improve spatial coverage, but city-scale deployment and long-term maintenance remain costly\cite{morawska2018applications}. Mobile sensing offers a complementary alternative by equipping routinely operating vehicles with low-cost sensors\cite{desouza2020air}.

\begin{figure}[!ht]
	\centering
	\includegraphics[width=0.9\columnwidth]{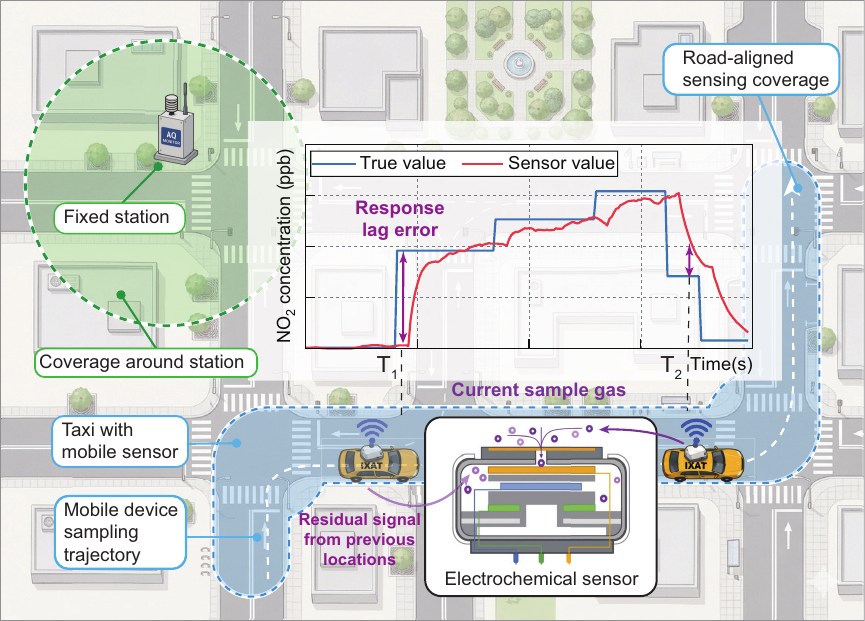}
	\caption{Illustration of road-aligned mobile sensing and lag-related historical influence on current sensor readings}
	\label{fig:spatiotemporal mixing}
\end{figure}

However, reliable calibration becomes more challenging when electrochemical sensors operate on moving vehicles. Such sensors have finite response and recovery times, typically 30 s to 150 s, and therefore may not respond instantaneously to changes in ambient NO$_{2}$ concentration\cite{zhou2025catua}. As a vehicle moves across different road environments, the sensor may enter a new location before its response to previous exposure has fully evolved. Temporal response lag can therefore manifest as a spatial mismatch, causing the current reading to retain information from recent observations and prior sensor states\cite{zarrar2023drive}. As illustrated in Fig.~\ref{fig:spatiotemporal mixing}, mobile sensor readings can thus exhibit both current and historical response effects\cite{liu2024mobiair}. This dependence is further complicated by irregular sampling intervals and variable vehicle displacement, since adjacent observations may represent substantially different temporal and spatial transitions. Reliable calibration therefore requires more than a pointwise mapping from sensor readings to reference concentrations. It also requires explicitly estimating the contribution of recent historical observations to the current sensor response.

Two practical constraints further complicate mobile NO$_{2}$ sensor calibration. First, in vehicle devices generate large volumes of continuous trajectory data, whereas reliable reference concentrations are available only from limited collocation experiments and therefore cover only a small fraction of sensor states and operating conditions\cite{dalbah2026veli}. Although unlabeled trajectories provide valuable information about sensor dynamics and vehicle motion, their concentration readings may already contain response lag, historical effects, drift and outliers. Treating these readings as concentration targets may therefore reinforce observation bias rather than learn representations aligned with reference measurements. Second, calibration reliability can vary substantially across observation conditions. Changes in sensor state, environmental context and historical influence may produce different error levels across samples. Point estimates alone cannot represent such variation, motivating sample level uncertainty estimation alongside calibrated concentration estimates\cite{patton2022non}.

Existing calibration methods only partially address these challenges. Mechanistic approaches use working and auxiliary electrode signals together with environmental variables to correct raw sensor responses\cite{alejo2024enhancing}. Although their response relationships are interpretable, they often rely on fixed or simplified calibration coefficients and therefore have limited flexibility under device variability, environmental interference and sensor drift\cite{ionascu2021calibration}. Machine learning methods such as linear regression\cite{kim2022long}, random forests\cite{dong2025calibration}, gradient boosting\cite{feng2024feasibility} and support vector regression\cite{chacon2025calibration} can learn nonlinear calibration mappings from collocated observations. However, these methods generally treat observations independently and mainly capture static relationships, with limited ability to represent response lag and historical dependence under vehicle motion\cite{hasenfratz2012fly}.

More recently, temporal calibration models based on recurrent networks, temporal convolutions, BERT and Transformer architectures have used historical observations to improve concentration estimates, including TESLA\cite{ahn2025real}, AirNet\cite{yu2020airnet} and STCM\cite{zhang2023stcm}. Most of these methods map temporal representations directly to calibrated concentrations, leaving historical influence implicit rather than explicitly estimating its overall strength and relative contributions. Under sparse reference labels, recent studies have exploited unlabeled measurements or pretrained representations to improve sensor calibration\cite{wang2023califormer,narayana2024sens,zhou2025catua}. However, using uncalibrated concentration readings as reconstruction targets may reinforce response lag, drift and other observation biases rather than learn representations aligned with reference measurements. These limitations motivate a calibration framework that explicitly models historical contributions using sensor response knowledge, learns sensor dynamics from unlabeled measurements without treating them as concentration references, and provides sample level uncertainty for the calibrated estimates.

To address these challenges, we propose the Mobility-Aware Residual Inversion Network (MobiRIN), a mechanism-informed framework for mobile NO$_{2}$ sensor calibration. MobiRIN first derives a context-conditioned apparent response from the working and auxiliary electrode signals while preserving the electrochemical response structure. A Mobility-Adaptive Mamba2 Encoder then models temporal state evolution according to actual sampling intervals, spatial displacement, vehicle speed, and changes in road and land use context. Within a finite historical window, the resulting states are used to estimate the overall historical influence and the relative contributions of valid past observations. These structured estimates are incorporated into a mechanism-informed calibration process to reduce the effect of historical response on the current concentration estimate.

To address sparse reference labels, MobiRIN pretrains on large-scale unlabeled mobile trajectories by reconstructing masked working and auxiliary electrode signals, followed by supervised fine tuning with a small set of collocated reference measurements. This avoids treating uncalibrated concentration readings as reference targets during representation learning. MobiRIN further estimates sample-level heteroscedastic uncertainty to reflect variations in calibration reliability across observation conditions. The main contributions of this study are threefold.

\begin{itemize}
	\item We propose a mechanism-informed framework for mobile NO$_{2}$ sensor calibration that explicitly models historical influence rather than relying solely on direct regression from temporal representations to concentrations. MobiRIN combines context-conditioned electrode response modeling with structured historical contribution estimation and uses the resulting information to guide concentration calibration and uncertainty estimation.
	
	\item We design a Mobility-Adaptive Mamba2 Encoder to represent sensor dynamics under irregular vehicle motion and support explicit historical contribution estimation. Actual sampling intervals, spatial displacement, vehicle speed, and changes in road and land use context are incorporated into the state evolution and writing and reading processes. The resulting states are used to estimate the overall historical influence and the relative contribution of recent observations within a finite historical window.
	
	\item We develop a staged learning strategy for calibration with sparse reference labels. MobiRIN learns sensor dynamics and mobility patterns by reconstructing masked working and auxiliary electrode signals from unlabeled trajectories, followed by supervised calibration with a small set of collocated reference measurements. This separates representation learning from concentration scale supervision and further provides sample-level heteroscedastic uncertainty for the calibrated estimates.
\end{itemize}

The remainder of this paper is organised as follows. Section \ref{Methodology} presents the problem formulation and MobiRIN framework. Section \ref{Evaluation and results} describes the experiments and reports the results. Section \ref{Conclusion} concludes the paper.

\section{Methodology}
\label{Methodology}
\subsection{Problem formulation and modeling assumptions}
\label{Problem formulation and modeling assumptions}
This study considers calibration of vehicle-mounted NO$_{2}$ sensors under sparse reference labels and irregular sampling. Observations are ordered by device and time, divided into continuous motion segments, and partitioned into windows of length $L$. For a batch of $B$ windows, let $\mathbf{X}=[\mathbf{x}_{b,t}]\in\mathbb{R}^{B\times L\times d_x}$, $\mathbf{M}=[m_{b,t}]\in\{0,1\}^{B\times L}$, and $\mathbf{M}^{y}=[m^{y}_{b,t}]\in\{0,1\}^{B\times L}$. The input $\mathbf{x}_{b,t}$ contains electrode signals, environmental variables, time and location information, vehicle motion, road context, and device identity. The masks $m_{b,t}$ and $m^{y}_{b,t}$ indicate valid observations and available reference labels, respectively. Invalid positions are excluded from state propagation and learning. We denote the unlabeled trajectories, labeled calibration samples, and electrode coefficient initialisation samples by $\mathcal{D}_{u}$, $\mathcal{D}_{l}$, and $\mathcal{D}_{\mathrm{init}}$, respectively.

Let $r_{b,t}$ denote the latent local NO$_{2}$ concentration, $y_{b,t}$ the available reference concentration, and $z_{b,t}$ the apparent sensor response after electrode calibration. Finite sensor response allows recent observations to influence the current response, while vehicle motion couples this temporal dependence with changing sampling locations. We therefore model the current response using the following mechanism-informed finite-memory approximation:

\begin{equation}
	z_{b,t}
	=
	(1-\rho_{b,t})r_{b,t}
	+
	\rho_{b,t}
	\sum_{k\in\mathcal{H}_{b,t}}
	\alpha_{b,t,k}z_{b,k}
\end{equation}

Here, $\mathcal{H}_{b,t}$ denotes the effective historical candidate set, $\rho_{b,t}\in[0,\rho_{\max})$ is the model-inferred historical influence intensity, and $\alpha_{b,t,k}\geq0$ is the relative contribution assigned to historical observation $k$, with $\sum_{k\in\mathcal{H}_{b,t}}\alpha_{b,t,k}=1$. The quantities $\rho_{b,t}$ and $\alpha_{b,t,k}$ are latent historical attribution variables learned under this structural assumption rather than directly observed physical residual fractions. They provide structured historical information for subsequent concentration calibration. The model outputs calibrated concentration estimates $\hat{\mathbf{R}}=[\hat r_{b,t}]\in\mathbb{R}^{B\times L}$ and heteroscedastic predictive variances $\hat{\boldsymbol{\Sigma}}^{2}=[\hat\sigma^{2}_{b,t}]\in\mathbb{R}_{+}^{B\times L}$.

\subsection{Framework overview}
\label{Framework overview}

\begin{figure}[!ht]
	\centering
	\includegraphics[width=\columnwidth]{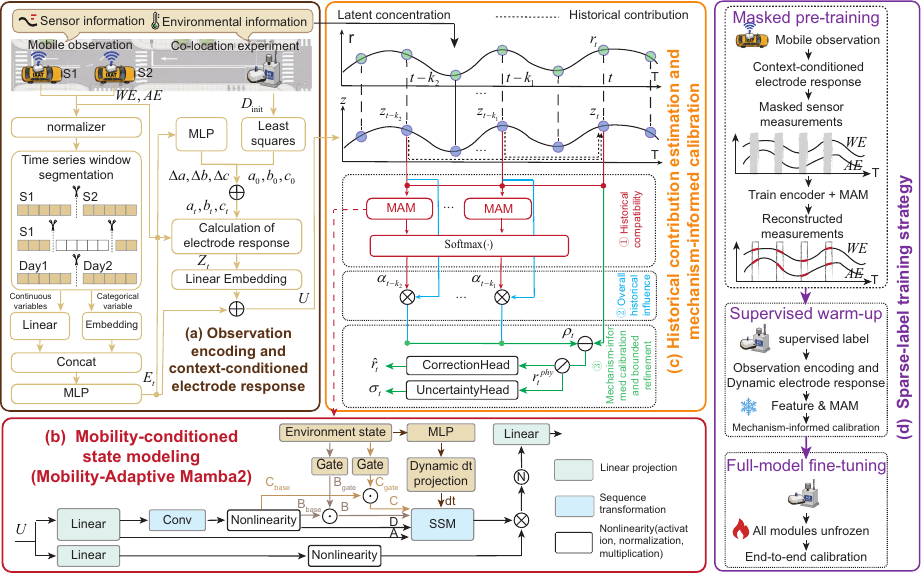}
	\caption{Overall architecture and stage-wise training strategy of MobiRIN}
	\label{fig:modelframework}
\end{figure}

As shown in Fig.~\ref{fig:modelframework}, MobiRIN organises mobile NO$_{2}$ calibration around explicit historical contribution modeling. It first derives a context-conditioned apparent response from the electrode signals to retain the electrochemical response structure. Because the effect of recent observations varies with irregular sampling and vehicle motion, a Mobility-Adaptive Mamba2 Encoder conditions temporal state evolution on the actual motion process. These states are then used, under the finite-memory formulation, to estimate the overall historical influence and the relative contributions of valid past observations. The resulting structured estimates are incorporated into a mechanism-informed calibration process, followed by bounded refinement and sample-level uncertainty estimation. To learn this framework with limited reference labels, MobiRIN combines masked electrode-signal pre-training, supervised warm-up, and full-model fine-tuning.

\subsection{Context-conditioned electrode response}
\label{Context-conditioned electrode response}
To provide a mechanism-informed response representation for historical contribution estimation, MobiRIN first constructs an apparent sensor response from the electrode signals and observation context. The observation encoder produces $\mathbf{E}=f_{\mathrm{enc}}(\mathbf{X},\mathbf{M})=[\mathbf{e}_{b,t}] \in\mathbb{R}^{B\times L\times d_h}$. For a typical electrochemical NO$_{2}$ sensor, the compensated response can be expressed as

\begin{equation}
	z^{\mathrm{mech}}_{b,t}
	=
	\frac{(WE_{b,t}-WE^{0}_{i_b})
		-n_T(T_{b,t})(AE_{b,t}-AE^{0}_{i_b})}{S_{i_b}}
\end{equation}

where $i_b$ denotes the device associated with window $b$. This relation motivates an affine representation of the working and auxiliary electrode signals. MobiRIN first estimates device-level initial coefficients $\boldsymbol{\beta}^{(0)}_{i} =[a^{(0)}_{i},b^{(0)}_{i},c^{(0)}_{i}]^{\top}$ from $\mathcal{D}_{\mathrm{init}}$, and then adapts them to the current context:

\begin{equation}
	\boldsymbol{\beta}_{b,t}
	=
	\mathcal{T}_{\beta}
	\left(
	\boldsymbol{\beta}^{(0)}_{i_b}
	+
	\mathbf{s}_{\beta}\odot
	\tanh\left(g_{\beta}(\mathbf{e}_{b,t})\right)
	\right)
\end{equation}

\begin{equation}
	z_{b,t}
	=
	[WE_{b,t},AE_{b,t},1]
	\boldsymbol{\beta}_{b,t}
\end{equation}

Here, $\mathcal{T}_{\beta}$ applies softplus to the first coefficient to ensure a positive working-electrode gain, while $\mathbf{s}_{\beta}$ bounds the context-dependent adjustment. The resulting $z_{b,t}$ is a context-dependent apparent response rather than an observed NO$_{2}$ concentration. All responses form $\mathbf{Z}=[z_{b,t}]\in\mathbb{R}^{B\times L}$ for subsequent mobility-conditioned state modeling and historical contribution estimation.

\subsection{Mobility-conditioned state modeling}
\label{Mobility-conditioned state modeling}
Adjacent observations in a mobile trajectory may represent different sampling intervals, travel distances, and road environments. MobiRIN therefore conditions temporal state evolution on the actual motion process before estimating historical contributions. The apparent response is first incorporated into the observation representation:

\begin{equation}
	\mathbf{u}_{b,t}
	=
	\operatorname{LN}
	\left(
	\mathbf{e}_{b,t}+\gamma_z\phi_z(z_{b,t})
	\right),
	\quad
	\mathbf{U}=[\mathbf{u}_{b,t}]
	\in\mathbb{R}^{B\times L\times d_h}
\end{equation}

where $\phi_z(\cdot)$ is a linear embedding. The mobility vector is defined as

\begin{equation}
	\mathbf{v}^{\mathrm{mob}}_{b,t}
	=
	[\log(1+\Delta t_{b,t}),\log(1+\Delta d_{b,t}),
	v^{s}_{b,t},q^{r}_{b,t},q^{l}_{b,t}]
\end{equation}

where $\Delta t_{b,t}$ and $\Delta d_{b,t}$ are the actual sampling interval and spatial displacement, $v^{s}_{b,t}$ is the normalised vehicle speed, and $q^{r}_{b,t}$ and $q^{l}_{b,t}$ indicate road and land-use transitions.

The Mamba2\cite{dao2024transformers} projection and causal convolution produce the base dynamic step, state-write term, state-read term, and state input:

\begin{equation}
	(\widetilde{\boldsymbol{\delta}}^{0}_{b,t},
	\mathbf{B}^{0}_{b,t},
	\mathbf{C}^{0}_{b,t},
	\mathbf{x}^{\mathrm{ssm}}_{b,t})
	=\Psi_{\mathrm{M2}}(\mathbf{u}_{b,t})
\end{equation}

The dynamic step is conditioned on the motion process as

\begin{equation}
	\boldsymbol{\delta}^{\mathrm{ssm}}_{b,t}
	=
	\operatorname{softplus}
	\left(
	\widetilde{\boldsymbol{\delta}}^{0}_{b,t}
	+
	\mathbf{W}_{\tau}
	\operatorname{softplus}
	\left(
	g_{\tau}(\mathbf{v}^{\mathrm{mob}}_{b,t})
	\right)
	\right)
\end{equation}

Local road context further modulates state writing and reading. Let

\begin{equation}
	\mathbf{v}^{\mathrm{ctx}}_{b,t}
	=
	[\mathbf{u}_{b,t};
	\mathbf{e}^{r}_{b,t};
	\mathbf{e}^{l}_{b,t};
	v^{s}_{b,t};
	x^{s}_{b,t};
	y^{s}_{b,t}]
\end{equation}

where $\mathbf{e}^{r}_{b,t}$ and $\mathbf{e}^{l}_{b,t}$ are road and land-use embeddings, and $x^{s}_{b,t}$ and $y^{s}_{b,t}$ are standardised projected coordinates. The conditioned state terms are

\begin{equation}
	\mathbf{B}^{\mathrm{ssm}}_{b,t}
	=
	\mathbf{B}^{0}_{b,t}
	\odot
	\left[
	\mathbf{1}
	+
	\tanh
	\left(
	g_B(\mathbf{v}^{\mathrm{ctx}}_{b,t})
	\right)
	\right]
\end{equation}

\begin{equation}
	\mathbf{C}^{\mathrm{ssm}}_{b,t}
	=
	\mathbf{C}^{0}_{b,t}
	\odot
	\left[
	\mathbf{1}
	+
	\tanh
	\left(
	g_C(\mathbf{v}^{\mathrm{ctx}}_{b,t})
	\right)
	\right]
\end{equation}

The resulting temporal representation is

\begin{equation}
	\mathbf{H} = \operatorname{Mamba2}_{\mathrm{mob}} 
	\left( \mathbf{U}, \boldsymbol{\Delta}^{\mathrm{ssm}}, \mathbf{B}^{\mathrm{ssm}}, 
	\mathbf{C}^{\mathrm{ssm}}; 
	\mathbf{M} \right) = [\mathbf{h}_{b,t}] 
	\in \mathbb{R}^{B\times L\times d_h}
\end{equation}

where $\boldsymbol{\Delta}^{\mathrm{ssm}} =[\boldsymbol{\delta}^{\mathrm{ssm}}_{b,t}]$, $\mathbf{B}^{\mathrm{ssm}} =[\mathbf{B}^{\mathrm{ssm}}_{b,t}]$, and $\mathbf{C}^{\mathrm{ssm}} =[\mathbf{C}^{\mathrm{ssm}}_{b,t}]$. The mask $\mathbf{M}$ prevents trajectory breaks and padding positions from propagating states. Mobility information modifies only the dynamic step and state write and read terms, preserving the remaining Mamba2 operations and its linear sequence complexity. The resulting $\mathbf{h}_{b,t}$ is used for subsequent historical contribution estimation.

\subsection{Historical contribution estimation and mechanism-informed calibration}
\subsubsection{Historical contribution estimation}
The mobility-conditioned state $\mathbf{h}_{b,t}$ encodes historical dependence but does not explicitly quantify the influence of recent observations. MobiRIN therefore estimates the relative historical contributions and their overall influence within a finite history. For each position $(b,t)$, the effective historical candidate set is

\begin{equation}
	\mathcal{H}_{b,t}=\left\{ k<t \mid t-k\leq K, \; 
	0<\Delta T_{b,t,k}\leq T_{\mathrm{res}},\; 
	g_{b,k}=g_{b,t},\; m_{b,k}=1 \right\}
\end{equation}

The pairwise motion context between the current and historical observations is represented by

\begin{equation}
	\mathbf{p}_{b,t,k}=[\log(1+\Delta T_{b,t,k}),
	\log(1+\Delta D_{b,t,k}),s^{r}_{b,t,k},s^{l}_{b,t,k}]
\end{equation}

where $\Delta D_{b,t,k}$ is the cumulative travel distance, and $s^{r}_{b,t,k}$ and $s^{l}_{b,t,k}$ denote road and land-use consistency. The compatibility score for each historical candidate is

\begin{equation}
	e_{b,t,k}
	=
	\frac{(\mathbf{W}_{q}\mathbf{h}_{b,t})^{\top}
		(\mathbf{W}_{k}\mathbf{h}_{b,k})}{\sqrt{d_h}}
	+g_p(\mathbf{p}_{b,t,k})
\end{equation}

and the relative historical contribution is obtained by masked normalisation:

\begin{equation}
	{{\alpha }_{b,t,k}}=\frac{m_{b,t,k}^{H}\exp ({{e}_{b,t,k}}-e_{b,t}^{\max })}{\sum\limits_{j=t-K}^{t-1}{m_{b,t,j}^{H}}\exp ({{e}_{b,t,j}}-e_{b,t}^{\max })}
\end{equation}

The overall historical influence is estimated as

\begin{equation}
	\rho_{b,t}
	=
	\rho_{\max}\operatorname{sigmoid}
	\left( g_{\rho}(\mathbf{h}_{b,t})
	\right)
\end{equation}

Here, $m^{H}_{b,t,k}$ is the historical candidate mask. The coefficient $\alpha_{b,t,k}$ represents the relative contribution assigned to historical observation $k$, while $\rho_{b,t}$ represents the model-inferred overall historical influence. Both are latent attribution variables learned under the finite-memory formulation rather than directly observed physical residual fractions. If $\mathcal{H}_{b,t}=\varnothing$, $\alpha_{b,t,k}$ and $\rho_{b,t}$ are set to zero. The resulting estimates provide structured historical information for subsequent mechanism-informed concentration calibration with complexity $\mathcal{O}(BLKd_h)$.

\subsubsection{Mechanism-informed calibration and bounded refinement}
\label{Mechanism-informed calibration and bounded refinement}
Given the relative historical contributions $\alpha_{b,t,k}$ and the overall historical influence $\rho_{b,t}$, MobiRIN first constructs a structured estimate of the historical contribution:

\begin{equation}
	\bar{z}^{\mathrm{hist}}_{b,t} = \sum_{k\in\mathcal{H}_{b,t}} \alpha_{b,t,k}z_{b,k}
\end{equation}

\begin{equation} 
	z^{\mathrm{hc}}_{b,t} = \rho_{b,t}\bar{z}^{\mathrm{hist}}_{b,t}
\end{equation}

Using the finite-memory formulation in Section~\ref{Problem formulation and modeling assumptions}, the mechanism-informed concentration estimate is

\begin{equation}
	r_{b,t}^{\mathrm{mech}} = \frac{ z_{b,t}-z^{\mathrm{hc}}_{b,t} }{ \max(1-\rho_{b,t},\epsilon_{\mathrm{den}}) }
\end{equation}

where $\epsilon_{\mathrm{den}}>0$ ensures numerical stability. If $\mathcal{H}_{b,t}=\varnothing$, then $\rho_{b,t}=0$ and $r_{b,t}^{\mathrm{mech}}=z_{b,t}$.

Because the finite-memory formulation is an approximation, a bounded correction is introduced to account for remaining systematic deviations:

\begin{equation}
	\Delta r_{b,t}
	=
	\Delta_{\max}
	\tanh\left(
	g_{\Delta}
	\left(
	[\mathbf{h}_{b,t};\mathbf{e}^{\mathrm{dev}}_{i_b}]
	\right)
	\right)
\end{equation}

\begin{equation}
	\hat r_{b,t}
	=
	\operatorname{softplus}
	\left(
	r^{\mathrm{mech}}_{b,t}
	+
	\Delta r_{b,t}
	\right)
\end{equation}

Here, $\mathbf{e}^{\mathrm{dev}}_{i_b}$ is the device embedding and $\Delta_{\max}$ bounds the correction magnitude. The final estimate therefore preserves the mechanism-informed calibration structure while allowing limited data-driven refinement.

\subsection{Sparse-label training and uncertainty estimation}
\subsubsection{Masked electrode signal pretraining}
Because reliable reference concentrations are sparse, MobiRIN exploits the unlabeled trajectories in $\mathcal{D}_{u}$ to learn sensor dynamics and mobility patterns. Rather than using uncalibrated concentration readings as reconstruction targets, which may preserve response lag and other observation biases, the model pretrains the observation encoder and Mobility-Adaptive Mamba2 Encoder by reconstructing masked working and auxiliary electrode signals. Let $\Omega_m$ denote the set of masked valid positions. The pretraining objective is

\begin{equation}
	\mathcal{L}_{\mathrm{pre}}
	=
	\frac{1}{|\Omega_m|}
	\sum_{(b,t)\in\Omega_m}
	\left[
	(\widehat{WE}_{b,t}-WE_{b,t})^2
	+(\widehat{AE}_{b,t}-AE_{b,t})^2
	\right]
\end{equation}

\subsubsection{Supervised calibration and heteroscedastic uncertainty estimation}
Masked electrode signal pretraining learns sensor and mobility representations from $\mathcal{D}_{u}$ without constraining the concentration scale. MobiRIN therefore uses $\mathcal{D}_{l}$ for supervised calibration. During warm-up, the observation encoder and Mobility-Adaptive Mamba2 Encoder are frozen, while the downstream calibration, historical contribution, bounded refinement, and uncertainty modules are optimised. The complete model is then unfrozen for joint fine tuning. To account for sample dependent calibration uncertainty, the uncertainty head uses the mobility-conditioned state and calibration-related information:

\begin{equation}
	\mathbf{u}^{\sigma}_{b,t}
	=
	[\mathbf{h}_{b,t};
	\mathbf{e}^{\mathrm{dev}}_{i_b};
	\hat r_{b,t};\rho_{b,t};|\Delta r_{b,t}|;|\mathcal{H}_{b,t}|/K]
\end{equation}

\begin{equation}
	\ell_{b,t}
	=
	\operatorname{clip}(g_{\sigma}(\mathbf{u}^{\sigma}_{b,t}),
	\ell_{\min},\ell_{\max}),
	\quad
	\hat\sigma^{2}_{b,t}=\exp(\ell_{b,t})
\end{equation}

where $\ell_{\min}$ and $\ell_{\max}$ bound the predicted log-variance. Let $\Omega_l=\{(b,t)\mid m_{b,t}=1,\;m^y_{b,t}=1,\;w_{b,t}>0\}$ denote the valid supervision set, where $w_{b,t}$ is the label weight. The weighted heteroscedastic Gaussian negative log-likelihood is

\begin{equation} 
	\mathcal{L}_{\mathrm{nll}} = \frac{ \sum\limits_{(b,t)\in\Omega_l} w_{b,t} \left[ \frac{1}{2} e^{-\ell_{b,t}} (y_{b,t}-\hat r_{b,t})^{2} + \frac{1}{2}\ell_{b,t} \right] }{ \sum\limits_{(b,t)\in\Omega_l}w_{b,t} + \epsilon_{\mathrm{w}} }
\end{equation}

where $\epsilon_{\mathrm{w}}>0$ ensures numerical stability. The bounded refinement is regularised by

\begin{equation} 
	\mathcal{L}_{\Delta} = \frac{1}{|\Omega_l|} \sum_{(b,t)\in\Omega_l} (\Delta r_{b,t})^{2}
\end{equation}

and the final supervised objective is

\begin{equation}
	\mathcal{L}_{\mathrm{sup}} = \mathcal{L}_{\mathrm{nll}} + \lambda_{\Delta}\mathcal{L}_{\Delta}
\end{equation}

where $\lambda_{\Delta}$ controls the refinement regularisation.

\section{Evaluation and results}
\label{Evaluation and results}
\subsection{Dataset description}
\label{Dataset description}
To study mobile NO$_2$ sensor calibration with abundant unlabeled observations but limited reference labels, we constructed a dataset from 320 in-vehicle devices in Guangzhou and collocation measurements at two fixed monitoring stations. The mobile trajectories were collected from 1 to 10 May 2023 at an average sampling interval of approximately 20 s. At each monitoring station, three low-cost NO$_2$ sensors of the same model as the in-vehicle devices were operated alongside the reference instrument from 1 January to 10 May 2023. Records from January to April formed \(\mathcal{D}_{\mathrm{init}}\) and were used only to initialise the device-level electrode coefficients. The May data were partitioned chronologically into training, validation, and test periods comprising days 1--7, day 8, and days 9--10, respectively. Mobile trajectories from the training period formed the unlabeled dataset \(\mathcal{D}_{u}^{\mathrm{tr}}\) for masked electrode-signal pre-training, while the corresponding collocation measurements formed the labeled training set \(\mathcal{D}_{l}^{\mathrm{tr}}\) for supervised calibration. Collocation measurements from day 8 formed the validation set \(\mathcal{D}_{l}^{\mathrm{val}}\) for hyperparameter and model selection, and those from days 9--10 formed the held-out test set \(\mathcal{D}_{l}^{\mathrm{te}}\) for final quantitative evaluation.

\subsection{Evaluation metrics and baselines}
\label{Evaluation metrics and baselines}
We evaluated concentration estimates using MAE, RMSE, and sMAPE. Predictive uncertainty was evaluated using PICP and MPIW at the 90\% and 95\% nominal levels. Final comparative performance was evaluated on the labeled collocation test set. Each method was trained with three independent random seeds, and the mean and standard deviation are reported.

We compared MobiRIN with the raw readings and 10 representative calibration methods covering conventional regression, temporal modeling, and recent deep sensor calibration. The baselines included MLR\cite{montgomery2012introduction}, SVR\cite{drucker1996support}, RF\cite{breiman2001random}, XGBoost\cite{chen2016xgboost}, LSTM\cite{hochreiter1997long}, TCN\cite{bai2018empirical}, DLinear\cite{zeng2023transformers}, TESLA\cite{ahn2025real}, AirNet\cite{yu2020airnet}, and Sens-BERT\cite{narayana2024sens}. All learning-based methods used the same chronological training, validation, and test partitions and were evaluated on the same labeled test samples.

\subsection{Overall performance}
\label{Overall performance}
Table~\ref{tab:overall_comparison} compares MobiRIN with representative calibration methods on the labeled collocation test set. The raw sensor readings showed substantial calibration errors, with an MAE of 23.70 ppb, an RMSE of 34.14 ppb, and an sMAPE of 0.43. All calibration methods reduced these errors to varying degrees. MobiRIN achieved the lowest mean errors across all three metrics, with an MAE of $7.86\pm0.48$ ppb, an RMSE of $9.97\pm0.37$ ppb, and an sMAPE of $0.22\pm0.02$. Compared with the raw readings, MobiRIN reduced MAE and RMSE by 66.84\% and 70.80\%, respectively. It also consistently outperformed the strongest baseline across the three metrics. Compared with XGBoost, the strongest baseline, MobiRIN reduced MAE, RMSE, and sMAPE by 5.76\%, 4.50\%, and 4.35\%, respectively. These results demonstrate the effectiveness of the complete MobiRIN framework for NO$_{2}$ sensor calibration under limited reference supervision.

\begin{table*}[!t]
	\centering
	\caption{Overall comparison with representative baseline methods.
		Values are reported as mean $\pm$ standard deviation. Best and
		second-best results are shown in \textbf{bold} and
		\underline{underlined}, respectively}
	\label{tab:overall_comparison}
	\normalsize
	\setlength{\tabcolsep}{7pt}
	\renewcommand{\arraystretch}{1.15}
	
	\begin{adjustbox}{max width=\textwidth,center}
		\begin{tabular}{
				@{}lccc
				@{\hspace{10pt}\vrule width 0.4pt\hspace{10pt}}
				lccc@{}
			}
			\toprule
			
			\textbf{Method}
			& \textbf{MAE}
			& \textbf{RMSE}
			& \textbf{sMAPE}
			&
			\textbf{Method}
			& \textbf{MAE}
			& \textbf{RMSE}
			& \textbf{sMAPE} \\
			
			\midrule
			
			Raw
			& $23.70 \pm 0.00$
			& $34.14 \pm 0.00$
			& $0.43 \pm 0.00$
			&
			TCN
			& $12.88 \pm 1.82$
			& $14.76 \pm 1.82$
			& $0.40 \pm 0.07$ \\
			
			MLR
			& $9.69 \pm 0.00$
			& $11.69 \pm 0.00$
			& $0.28 \pm 0.00$
			&
			DLinear
			& $9.70 \pm 1.41$
			& $11.91 \pm 1.48$
			& $0.29 \pm 0.05$ \\
			
			SVR
			& $11.59 \pm 0.00$
			& $14.43 \pm 0.00$
			& $0.37 \pm 0.00$
			&
			TESLA
			& $9.43 \pm 0.20$
			& $11.91 \pm 0.24$
			& $0.27 \pm 0.01$ \\
			
			RF
			& $9.38 \pm 0.11$
			& $11.85 \pm 0.11$
			& $0.26 \pm 0.01$
			&
			AirNet
			& $8.96 \pm 0.26$
			& $10.79 \pm 0.38$
			& $0.27 \pm 0.01$ \\
			
			XGBoost
			& \underline{$8.34 \pm 0.33$}
			& \underline{$10.44 \pm 0.40$}
			& \underline{$0.23 \pm 0.01$}
			&
			Sens-BERT
			& $10.85 \pm 0.87$
			& $12.80 \pm 0.99$
			& $0.32 \pm 0.03$ \\
			
			LSTM
			& $10.57 \pm 1.54$
			& $12.91 \pm 1.57$
			& $0.30 \pm 0.06$
			&
			\textbf{MobiRIN}
			& $\mathbf{7.86 \pm 0.48}$
			& $\mathbf{9.97 \pm 0.37}$
			& $\mathbf{0.22 \pm 0.02}$ \\
			
			\bottomrule
		\end{tabular}
	\end{adjustbox}
\end{table*}

\begin{figure}[!htb]
	\centering
	\includegraphics[width=0.9\columnwidth]{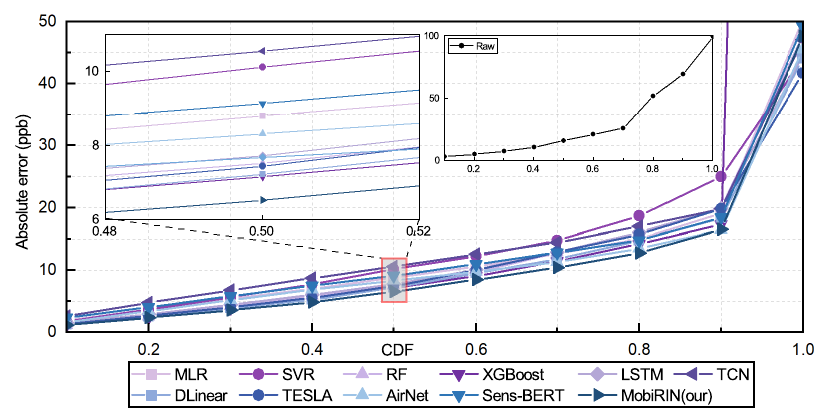}
	\caption{Cumulative distribution of absolute errors for calibrated NO$_2$ estimates}
	\label{fig:Cumulative distribution of absolute errors for NO$_2$ concentration inversion}
\end{figure}

Fig.~\ref{fig:Cumulative distribution of absolute errors for NO$_2$ concentration inversion} further compares the absolute error distributions using the best-performing run of each method. The raw readings exhibited a pronounced long tail, with a 90th percentile error of 68.77 ppb. MobiRIN maintained lower errors over most of the cumulative distribution, with a median absolute error of 6.50 ppb, compared with 7.13 ppb for XGBoost and 8.29 ppb for AirNet. This indicates that the improvement extends beyond the mean error to a broader range of test samples.

\begin{figure}[!htb]
	\centering
	\includegraphics[width=0.9\columnwidth]{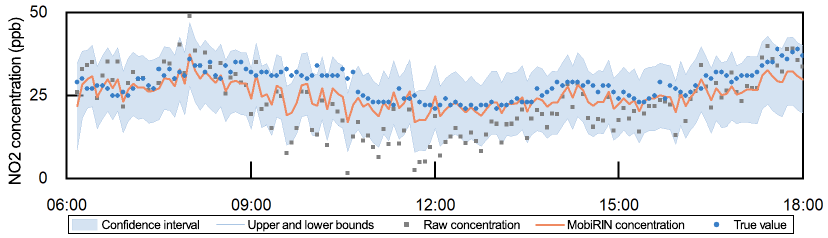}
	\caption{Sample-level prediction intervals produced by MobiRIN}
	\label{fig:Uncertainty quantification of MobiRIN for NO$_2$ prediction interval}
\end{figure}

Fig.~\ref{fig:Uncertainty quantification of MobiRIN for NO$_2$ prediction interval} illustrates the sample-level prediction intervals produced by MobiRIN. At the 90\% and 95\% nominal levels, the model achieved PICP values of 0.68 and 0.75, with corresponding MPIW values of 19.85 ppb and 23.65 ppb. 

\subsection{Sensitivity to the masking ratio}
\label{Sensitivity to the Masking Ratio}
To examine the sensitivity of MobiRIN to the masking ratio during masked electrode pre-training, we evaluated seven ratios from 0.05 to 0.35 while keeping the masking strategy and other training settings fixed. As shown in Table~\ref{tab:masking_rate}, a ratio of 0.20 yielded the lowest point-estimation errors among the evaluated settings. Lower ratios make signal reconstruction relatively easy and provide weaker pressure to learn broader sensor dynamics, whereas higher ratios remove more electrode context and increase reconstruction difficulty. These results suggest that moderate masking is more effective for learning useful representations from unlabeled mobile trajectories.

\begin{table*}[!t]
	\centering
	\caption{Sensitivity analysis of the masking ratio. Best and second-best
		point-estimation results are shown in \textbf{bold} and
		\underline{underlined}, respectively}
	\label{tab:masking_rate}
	\normalsize
	\setlength{\tabcolsep}{10pt}
	\renewcommand{\arraystretch}{1.12}
	
	\begin{adjustbox}{max width=\textwidth,center}
		\begin{tabular}{
				@{}c
				@{\hspace{6pt}\vrule width 0.4pt\hspace{6pt}}
				ccccc@{}
			}
			\toprule
			
			\textbf{Masking ratio}
			& \textbf{MAE}
			& \textbf{RMSE}
			& \textbf{sMAPE}
			& \textbf{90\% MPIW}
			& \textbf{95\% MPIW} \\
			
			\midrule
			
			0.05
			& 8.75
			& 10.85
			& 0.25
			& \underline{19.89}
			& \underline{23.70} \\
			
			0.10
			& 8.21
			& 10.31
			& 0.23
			& 20.54
			& 24.48 \\
			
			0.15
			& \underline{7.93}
			& \underline{10.05}
			& \underline{0.22}
			& 20.77
			& 24.74 \\
			
			0.20
			& \textbf{7.86}
			& \textbf{9.97}
			& \textbf{0.22}
			& \textbf{19.85}
			& \textbf{23.65} \\
			
			0.25
			& 8.09
			& 10.23
			& 0.22
			& 22.14
			& 26.38 \\
			
			0.30
			& 8.41
			& 10.45
			& 0.24
			& 21.13
			& 25.17 \\
			
			0.35
			& 8.67
			& 10.72
			& 0.24
			& 20.12
			& 23.97 \\
			
			\bottomrule
		\end{tabular}
	\end{adjustbox}
\end{table*}

\subsection{Sensitivity to sequence length}
\label{sec:sequence_length}
To examine the sensitivity of MobiRIN to the input sequence length, we evaluated $L \in \{64, 96, 128, 192, 256\}$ while keeping the model architecture and training settings fixed, with the window stride set to $L/2$. As shown in Table~\ref{tab:sequence_length}, $L=128$ yielded the lowest point-estimation errors among the evaluated settings. Shorter sequences provide limited temporal context for modeling sensor dynamics, whereas longer sequences introduce more distant and heterogeneous observations into the temporal representation. The results suggest that a moderate sequence length provides a more effective context for mobile sensor calibration.

\begin{table*}[!t]
	\centering
	\caption{Sensitivity analysis of the sequence length. Best and second-best
		point-estimation results are shown in \textbf{bold} and
		\underline{underlined}, respectively}
	\label{tab:sequence_length}
	\normalsize
	\setlength{\tabcolsep}{10pt}
	\renewcommand{\arraystretch}{1.12}
	
	\begin{adjustbox}{max width=\textwidth,center}
		\begin{tabular}{
				@{}c
				@{\hspace{6pt}\vrule width 0.4pt\hspace{6pt}}
				ccccc@{}
			}
			\toprule
			
			\textbf{Sequence length}
			& \textbf{MAE}
			& \textbf{RMSE}
			& \textbf{sMAPE}
			& \textbf{90\% MPIW}
			& \textbf{95\% MPIW} \\
			
			\midrule
			
			64
			& 8.83
			& 10.87
			& 0.26
			& \textbf{18.96}
			& \textbf{22.59} \\
			
			96
			& 9.10
			& 11.10
			& 0.26
			& 21.88
			& 26.06 \\
			
			128
			& \textbf{7.86}
			& \textbf{9.97}
			& \textbf{0.22}
			& \underline{19.85}
			& \underline{23.65} \\
			
			192
			& 8.31
			& 10.31
			& 0.24
			& 21.97
			& 26.18 \\
			
			256
			& \underline{8.23}
			& \underline{10.22}
			& \underline{0.23}
			& 22.06
			& 26.29 \\
			
			\bottomrule
		\end{tabular}
	\end{adjustbox}
\end{table*}

\subsection{Ablation study}
\label{Ablation study}
To assess the contributions of the main training stages and model components, we removed masked electrode pre-training, supervised warm-up, historical contribution estimation, bounded refinement, and mobility conditioning from MobiRIN. Without pre-training, the model was randomly initialised and trained only on labeled data. Without supervised warm-up, the pretrained model proceeded directly to full-model fine-tuning with the same number of supervised optimisation steps. Historical contribution estimation was disabled by setting $\rho_{b,t}=0$, while bounded refinement was removed by setting $\Delta r_{b,t}=0$. For the variant without mobility conditioning, Mobility-Adaptive Mamba2 was replaced with standard Mamba2 of the same model scale. All variants used the same data split, model dimensions, and evaluation procedure.

As shown in Table~\ref{tab:ablation_study}, removing any component increased all three point-estimation errors. The largest degradation occurred without masked electrode pre-training, indicating the importance of learning sensor dynamics and mobility patterns from unlabeled trajectories. Removing mobility conditioning or bounded refinement also produced clear performance losses. Explicit historical contribution estimation yielded a smaller but consistent improvement, showing that structured historical modeling provides complementary information beyond the temporal representation learned by Mamba2. Overall, the ablation results support the complementary roles of the proposed components in mobile NO$_{2}$ sensor calibration.

\begin{table*}[!t]
	\centering
	\caption{Ablation results for the main components and training stages of MobiRIN}
	\label{tab:ablation_study}
	\normalsize
	\setlength{\tabcolsep}{10pt}
	\renewcommand{\arraystretch}{1.12}
	
	\begin{adjustbox}{max width=\textwidth,center}
		\begin{tabular}{
				@{}l
				@{\hspace{6pt}\vrule width 0.4pt\hspace{6pt}}
				ccccc@{}
			}
			\toprule
			
			\textbf{Variant}
			& \textbf{MAE}
			& \textbf{RMSE}
			& \textbf{sMAPE}
			& \textbf{90\% MPIW}
			& \textbf{95\% MPIW} \\
			
			\midrule
			
			Full MobiRIN
			& 7.86
			& 9.97
			& 0.22
			& 19.85
			& 23.65 \\
			
			w/o masked electrode pre-training
			& 9.43
			& 11.78
			& 0.27
			& 19.38
			& 23.09 \\
			
			w/o supervised warm-up
			& 8.35
			& 10.42
			& 0.24
			& 20.90
			& 24.90 \\
			
			w/o historical contribution estimation
			& 8.17
			& 10.18
			& 0.23
			& 21.84
			& 26.02 \\
			
			w/o bounded refinement
			& 9.16
			& 11.29
			& 0.26
			& 22.54
			& 26.85 \\
			
			w/o mobility conditioning
			& 8.69
			& 10.78
			& 0.24
			& 20.46
			& 24.38 \\
			
			\bottomrule
		\end{tabular}
	\end{adjustbox}
\end{table*}

\section{Conclusion}
\label{Conclusion}
This study presented MobiRIN for mobile NO$_{2}$ sensor calibration under historical response effects and limited reference supervision. Guided by sensor response mechanisms, MobiRIN explicitly estimates the contribution of recent historical observations and incorporates this information into concentration calibration rather than leaving temporal effects entirely implicit. The framework further combines mobility conditioned temporal modeling, masked electrode pre-training, bounded refinement, and sample-level heteroscedastic uncertainty estimation.

Using unlabeled vehicle trajectories from Guangzhou for pre-training and labeled collocation measurements for evaluation, MobiRIN achieved an MAE of $7.86\pm0.48$ ppb, an RMSE of $9.97\pm0.37$ ppb, and an sMAPE of $0.22\pm0.02$, yielding the lowest mean errors among the compared methods. Although the current quantitative evaluation is based on fixed-site collocation measurements, the unlabeled pre-training data were collected from real vehicle trajectories and therefore expose the model to mobile sensing dynamics. Future work will further evaluate MobiRIN against high-precision references under on-road mobile conditions and examine its generalisability across devices and regions.

\section*{Competing Interests}
The authors have no relevant financial or non-financial interests to disclose.

\end{document}